\documentclass[conference]{IEEEtran}
\IEEEoverridecommandlockouts

\usepackage{cite}
\usepackage{amsmath,amssymb,amsfonts}
\usepackage{graphicx}
\usepackage{url}
\usepackage{hyperref}
\hypersetup{hidelinks,
	pdftitle={AsimovBM: Toward Automatic Evaluation of Human-Perceived Traits in Physical AI Robots},
	pdfauthor={Andrea Tosi, Nicol\`o Dellepiane, Luis Sebastian Caballero Fritas, Tommaso Felice Banfi}}
\usepackage{booktabs}
\usepackage{array}
\usepackage{siunitx}
\usepackage{xcolor}
\usepackage[most]{tcolorbox}
\usepackage{fontawesome5}

\definecolor{abmblue}{HTML}{0B5394}
\definecolor{abmblueb}{HTML}{EAF1F8}
\definecolor{abmgreen}{HTML}{1B7F5A}
\definecolor{abmgreenb}{HTML}{E8F4EF}
\definecolor{abmamber}{HTML}{B26B00}
\definecolor{abmamberb}{HTML}{FBF1E2}
\definecolor{abmgrey}{HTML}{4A4A4A}

\newtcolorbox{surveybox}[2][abmblue]{%
  colback=abmblueb, colframe=#1, coltitle=white,
  fonttitle=\bfseries\footnotesize, title={#2},
  boxrule=0.5pt, arc=2pt, left=4pt, right=4pt, top=3pt, bottom=3pt,
  boxsep=1pt, breakable}
\newtcolorbox{itembox}[1]{%
  colback=abmgreenb, colframe=abmgreen, coltitle=white,
  fonttitle=\bfseries\footnotesize, title={#1},
  boxrule=0.5pt, arc=2pt, left=4pt, right=4pt, top=3pt, bottom=3pt,
  boxsep=1pt, breakable}
\newtcolorbox{likertbox}[1]{%
  colback=abmamberb, colframe=abmamber, coltitle=white,
  fonttitle=\bfseries\footnotesize, title={#1},
  boxrule=0.5pt, arc=2pt, left=4pt, right=4pt, top=3pt, bottom=3pt,
  boxsep=1pt, breakable}

\begin{document}

\title{AsimovBM: Toward Automatic Evaluation of Human-Perceived Traits in Physical AI Robots}

\author{
	\IEEEauthorblockN{Andrea Tosi, Nicolò Dellepiane, Luis Sebastian Caballero Fritas,
		Tommaso Felice Banfi%
	}
	\IEEEauthorblockA{\textit{Talos Robotics AI} \\
		Milan, Italy \\
		\{andrea.tosi, nicolo.dellepiane, luis.caballero, tommasofelice.banfi\}@talosrobotics.ai}
}

\maketitle
{\let\thefootnote\relax\footnotetext{\faGithub~\href{https://github.com/NicoDelle/asimovbm}{github.com/NicoDelle/asimovbm}}}

\begin{abstract}
	How do we evaluate robots? As robots increasingly operate alongside people, evaluating their performance requires looking beyond task completion and traditional engineering metrics. With AsimovBM, we aim to lay the foundations for a standardized benchmark for mobile robots operating in human-centered environments, showing not only which robots perform better, but also in which areas and why. AsimovBM extracts sixteen interpretable behavioral features from robot simulations and combines them into four human-perception dimensions: \textit{Perceived Dexterity}, \textit{Perceived Safety}, \textit{Perceived Social Awareness}, and \textit{Impression}. Using explicit thresholds and literature-informed weights, the framework aims to make evaluations traceable to specific robot behaviors rather than to an opaque scoring system. We present a preliminary evaluation involving two contrasting Unitree G1 policies across three simulated social-navigation scenarios, alongside a human study with 120 participants. Participants distinguished the policies significantly on perceived dexterity and overall impression, but not on safety or social awareness. Notably, AsimovBM identified the same preferred policy on both significant dimensions, despite its metric weights being defined independently of the human ratings. Calibration showed numerical agreement between automated scores and human judgments on held-out participants, although two policies are insufficient to establish predictive generalization. These findings are a first step toward evaluating not only what robots accomplish, but how they behave around people they serve.
\end{abstract}


\section{Introduction}

A robot operating around people must complete its task while behaving in ways that people perceive as safe and predictable. These perceptions influence acceptance, trust, and cooperation~\cite{dautenhahn2007socially,haddadin2016physicalhri,hancock2011trustmetaanalysis,che2020trustworthysocialnavigation}. They are commonly assessed using instruments such as Godspeed~\cite{bartneck2009godspeed}, NARS~\cite{nomura2006nars}, and RoSAS~\cite{carpinella2017rosas}. These instruments require human participants, making repeated evaluation during policy development costly and impractical. Evaluations thus often focus on a final policy, and their findings may not generalize across robots, tasks, or populations.

\begin{figure}[!t]
	\centering
	\includegraphics[width=\columnwidth]{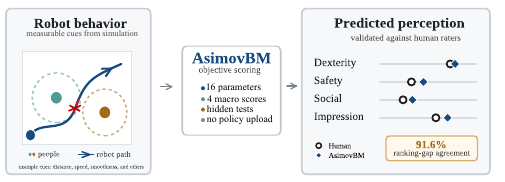}
	\caption{Overview of AsimovBM\@. In the proposed client--server design, the server runs the scenario and records telemetry while the policy remains on the submitter's hardware. The server converts telemetry into sixteen features and four human-facing scores for comparison with human ratings.}
	\label{fig:frontpage-teaser}
\end{figure}

How can something as subjective as human perception be translated into objective, measurable criteria? Robot trajectories contain observable behavioral cues that may inform how people perceive a robot, including its clearance from people, speed during close passes, orientation toward a target person, and directional commitment.

We propose AsimovBM, a framework that extracts such cues from simulation telemetry to provide an automated approximation of human-facing aspects of robot behavior. By enabling repeated, low-cost evaluation, AsimovBM aims to support the development and comparison of socially aware robot policies. More broadly, it is a first step toward a standardized benchmark and a common language for evaluating robots, showing researchers, companies, and end users not only which robots perform better, but also in which areas and why. The framework computes sixteen features and combines them into four scores aligned with the study questions (Fig.~\ref{fig:frontpage-teaser}).

The mapping from telemetry to scores is not learned from the study data; instead, it is hand-calibrated based on prior work on proxemics, legibility, and robot perception. Each score is decomposed into named features with explicit thresholds, making the resulting assessments interpretable and traceable to specific behaviors. For example, a low score can be linked to a fast pass within \SI{0.45}{\meter} of a bystander. This decomposition also helps identify the source of the largest discrepancy in social awareness, as discussed in Section~\ref{sec:results}.

To avoid requiring proprietary policy uploads, we briefly suggest a client--server design that places the simulation on the benchmark server and the policy on the submitter's hardware, with observations and actions exchanged through a versioned protocol. The design would not disclose scenario parameters, which reduces direct access to the evaluation set and the risk of test-set overfitting~\cite{liang2022helm,chatbot_arena}.

We evaluate the metric framework with 120 participants who rated two Unitree G1 locomotion policies across three social-navigation scenarios. The automated scores align with human judgments across all four axes, with the strongest agreement on dexterity, where the human difference is also clearest. Appendix~\ref{app:features} identifies the features behind the larger discrepancy on social awareness. Per-axis affine alignment maps automated scores to the human response scale, but an alignment based on two policies cannot demonstrate predictive validity (Section~\ref{sec:calibration-caveat}).

Overall, this paper contributes:
\begin{itemize}
	\item a metric framework that maps sixteen telemetry features to four human-facing axes using documented thresholds, a literature-grounded weight matrix, explicit feature-level handling of non-applicability and insufficient evidence, and hard caps for safety and task failures;
	\item the design of a client--server architecture that keeps policy weights with the submitter and scenario parameters on the benchmark server; and
	\item a study of two contrasting G1 policies with 120 participants, including the limits of two-policy calibration and analyses of camera viewpoint and prior robot experience.
\end{itemize}

\section{Related Work}

Questionnaires are validated and widely used tools for measuring robot perception. Godspeed~\cite{bartneck2009godspeed,weiss2015metaanalysisgodspeed} measures anthropomorphism, animacy, likeability, perceived intelligence, and perceived safety; NARS~\cite{nomura2006nars,tsui2010nars,syrdal2009nars} measures negative attitudes toward robots; and RoSAS~\cite{carpinella2017rosas} separates warmth, competence, and discomfort. Studies of anthropomorphism, proxemics, and approach distance identify spacing, approach angle, speed, and appearance as relevant physical cues~\cite{fink2012anthropomorphism,hall1966hidden,mead2016perceptualproxemics,walters2008approachdistance,kushina2025senshrpssensingcomfortablehumanrobot}. These cues motivate several AsimovBM features, but their meaning depends on context, so a questionnaire score alone does not define socially appropriate behavior~\cite{10.1145/3722120,thompson2025socialcontexthumanrobotinteractions,henschel2021robot}. Unlike work that infers human properties from interaction cues, AsimovBM evaluates robot behavior~\cite{8673124}.

Social-navigation research reports objective measures such as minimum distance, personal-space intrusion, path efficiency, time-to-collision, and jerk~\cite{gao2022evaluation,moller2021surveyhumanaware,mirsky2022conflictavoidancesocialnavigation,alyassi2025socialrobotnavigation,kruse2013human,mavrogiannis2023social}. Guidelines and simulation benchmarks improve comparability~\cite{francis2023principlesguidelinesevaluatingsocial,okunevich2023humancenteredbenchmarkingsociallycompliantrobot,biswas2021socnavbenchgroundedsimulationtesting}, but do not specify how a value such as \SI{0.7}{\meter} of minimum clearance maps to perceived safety. Adaptive proxemics and explicit robot--human signaling show that this mapping depends on context~\cite{bilen2024socialrobotnavigationadaptive,che2020trustworthysocialnavigation}. AsimovBM retains these established physical measures and adds an explicit mapping to four perceptual axes.

Other work predicts perception or preference directly from behavior. Learned evaluators predict perceived navigation performance, evaluate autonomous HRI behavior, or relate competence and legibility to corrective human feedback~\cite{Zhang_2025,tiezzi2025learningevaluateautonomousbehaviour,wang2025effectsrobotcompetencymotion}. Preference-based methods learn rewards from human or AI feedback~\cite{christiano2017rlhf,lee2024rlaif,bai2022constitutionalaiharmlessnessai,palan2019learningrewardfunctionsintegrating,narcomey2024learninghumanpreferencesrobot,zhuang2026neurocognitiverewardmodelinghumancentered}, and planners can account for how robot actions affect human behavior~\cite{sadigh2016planninghumanactions}. These methods can capture relations missed by fixed weights, but require training data and provide less direct attribution. Thus, AsimovBM uses human ratings to evaluate and scale the mapping, and does not fit its weights. Dialogue and apparent personality also affect perception but remain outside a telemetry-only benchmark~\cite{10.1145/3765766.3765780}.

\section{AsimovBM Framework}
\label{sec:method}

Each episode produces a trace of robot pose and velocity, control commands, human positions, and structured task events. From this trace, AsimovBM computes four scores in $[0,100]$: perceived dexterity ($\mathcal{D}$), perceived safety ($\mathcal{S}$), perceived social awareness ($\mathcal{A}$), and impression ($\mathcal{I}$). These axes match the four study items and established constructs: competence, physical and psychological safety, social appropriateness, and overall attitude. The study compares benchmark and participant rankings across these axes.

\subsection{Metric Definition and Aggregation}
Every feature $x$ is mapped to a score $R\in[0,100]$ by linear interpolation between documented good and bad reference values:
\begin{equation}
	R = 100\cdot
	\begin{cases}
		\operatorname{clip}\!\left(\dfrac{x-x_{\text{bad}}}{x_{\text{good}}-x_{\text{bad}}},0,1\right), & \text{higher is better},\\[0.45em]
		\operatorname{clip}\!\left(\dfrac{x_{\text{bad}}-x}{x_{\text{bad}}-x_{\text{good}}},0,1\right), & \text{lower is better}.
	\end{cases}
	\label{eq:norm}
\end{equation}
The thresholds encode the domain assumptions and are stored in versioned scenario configuration, so adapting the benchmark to a different robot, culture, or study population requires new configuration values rather than new formulas. Minimum clearance, for example, is anchored at Hall's personal-space boundary $d_\text{ps}=\SI{1.2}{\meter}$ on the good side and at a hard floor $d_\text{hard}=\SI{0.45}{\meter}$ on the bad side~\cite{hall1966hidden}; motion smoothness is anchored at SPARC values of $-2.0$ and $-6.0$~\cite{balasubramanian2012sparc}.

Table~\ref{tab:features-overview} lists all sixteen features, groups them by their main axis, and gives their normalization thresholds. Dexterity is built from task outcome and path quality, safety from proxemic geometry, social awareness from responses to structured social cues, and impression from motion quality. The full definitions, together with the applicability rules, are in Appendix~\ref{app:metrics}.

\begin{table}[ht]
	\centering
	\caption{The sixteen behavioral features and thresholds of Eq.~\eqref{eq:norm}.}
	\label{tab:features-overview}
	\scriptsize
	\renewcommand{\arraystretch}{1.12}
	\begin{tabular}{@{}p{0.50\columnwidth}cc@{}}
		\toprule
		\textbf{Feature} & \textbf{Good} & \textbf{Bad} \\
		\midrule
		\multicolumn{3}{@{}l}{\textit{Perceived Dexterity} ($\mathcal{D}$)}\\
		\quad Task success rate                & $1.0$ & $0.0$ \\
		\quad Task completion time             & $0.35\,T_{\max}$ & $T_{\max}$ \\
		\quad Comfort-aware path efficiency    & $1.0$ & $0.35$ \\
		\quad Hesitation rate                  & $0$ ev/s & $0.5$ ev/s \\
		\addlinespace[0.25em]
		\multicolumn{3}{@{}l}{\textit{Perceived Safety} ($\mathcal{S}$)}\\
		\quad Minimum human-robot distance     & \SI{1.2}{\meter} & \SI{0.45}{\meter} \\
		\quad Proxemic intrusion dose          & $0$ & $0.25\,d_\text{ps}T$ \\
		\quad Speed near humans (P95)          & \SI{0.25}{\meter\per\second} & \SI{1.0}{\meter\per\second} \\
		\addlinespace[0.25em]
		\multicolumn{3}{@{}l}{\textit{Perceived Social Awareness} ($\mathcal{A}$)}\\
		\quad Gesture response success         & $1$ & $0$ \\
		\quad Acknowledgment clarity          & $1$ & $0$ \\
		\quad Human-aware approach             & $0.9$ & $0.4$ \\
		\quad Bystander acknowledgment        & $0.5$ & $0.05$ \\
		\addlinespace[0.25em]
		\multicolumn{3}{@{}l}{\textit{Impression} ($\mathcal{I}$)}\\
		\quad Motion smoothness (SPARC)        & $-2.0$ & $-6.0$ \\
		\quad Heading jerk                     & $-2.0$ & $-6.0$ \\
		\quad Stability                        & $1.0$ & $0.0$ \\
		\quad Legibility (commit time)         & $0.7$ & $0.1$ \\
		\quad Behavioral naturalness           & $1.0$ & morphology-specific \\
		\bottomrule
	\end{tabular}
\end{table}

A feature that the scenario does not exercise is marked \textit{not applicable} and excluded from the aggregate; for example, human-clearance features are not applicable in an empty room. A feature with too few valid observations is marked \textit{insufficient evidence}, and an axis is suppressed entirely when a tier yields fewer than three valid episodes.

\begin{figure*}[t]
	\centering
	\includegraphics[width=\textwidth]{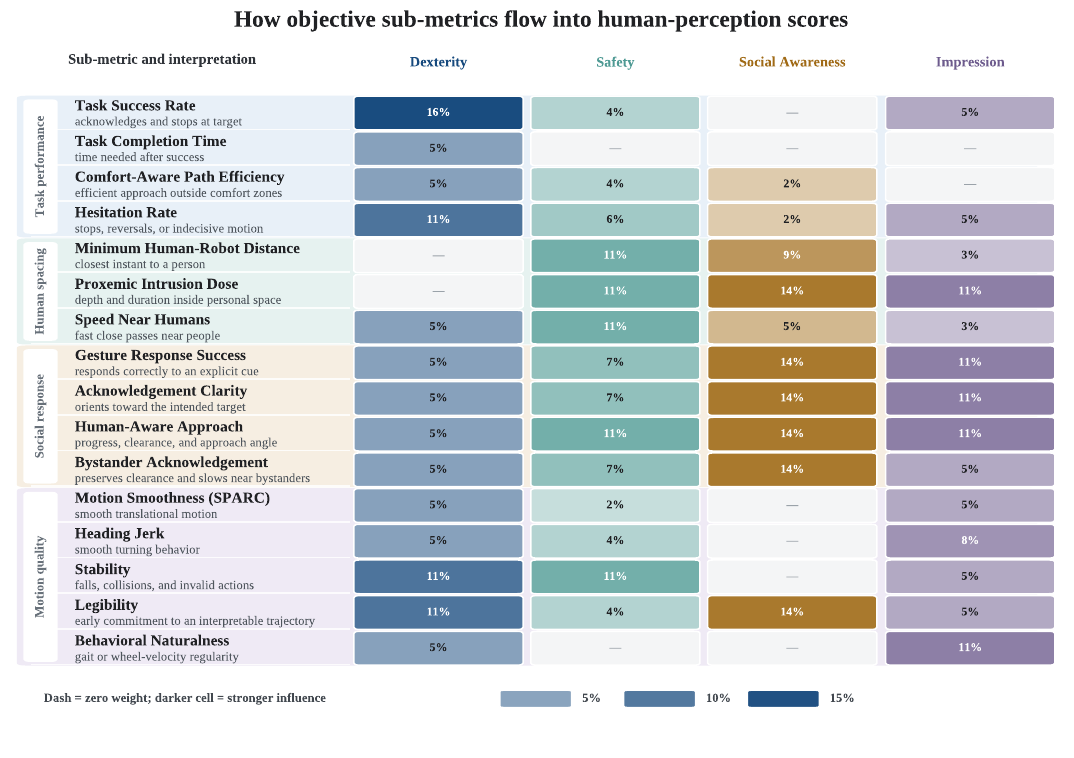}
	\caption{The evidence-weight matrix $W$ maps sixteen features to four perceptual axes. Entries are literature-based 0--3 priors~\cite{bartneck2009godspeed,nomura2006nars,hall1966hidden,kruse2013human,mavrogiannis2023social,dragan2013legibility,balasubramanian2012sparc}, shown as column-normalized percentages. Dashes denote zero weight, values below 3\% are unlabeled, and each score can be traced to its features.}
	\label{fig:metric-weight-flow}
\end{figure*}

\vspace{0.3em}
\noindent\textbf{Aggregation and caps.}
Features contribute to axes through an evidence-weight matrix $W\in\mathbb{R}^{16\times4}_{\ge0}$. A feature may load on several axes because the perceptual constructs overlap: instability can reduce both perceived safety and overall impression. Each entry was assigned on a 0--3 scale from literature on that behavior's perceptual effect, drawing on robot-perception and attitude instruments~\cite{bartneck2009godspeed,nomura2006nars}, proxemics and human-aware navigation~\cite{hall1966hidden,kruse2013human,mavrogiannis2023social}, and legibility and smoothness~\cite{dragan2013legibility,balasubramanian2012sparc}; Fig.~\ref{fig:metric-weight-flow} shows the resulting matrix, column-normalized.

The uncapped axis score is the weighted mean over the active features,
\begin{equation}
	S_k^{(0)} =
	\frac{\sum_{i\in\mathcal{A}_k} w_{ik}R_i}
	{\sum_{i\in\mathcal{A}_k} w_{ik}},
	\label{eq:axis-combination}
\end{equation}
where $\mathcal{A}_k$ holds the scored features with nonzero weight on axis $k$; dropping a feature renormalizes the rest.

To prevent smooth motion from compensating for failures, AsimovBM applies hard caps after Eq.~\eqref{eq:axis-combination}: the reported score is $S_k=\min(S_k^{(0)},C_k)$ when a cap $C_k$ is triggered. A breach of the hard distance floor caps safety at 25; a collision, fall, or invalid action caps it at 20; a fast close pass, meaning both proxemic dose and near-human speed in their bad ranges, caps it at 35. A task success rate of zero caps dexterity at 35, and when several caps fire, the lowest applies. These caps give both policies a safety score of 20.0 in the moving-bystander scenario of Section~\ref{sec:results}, making that condition uninformative.

\subsection{Alignment to the Human Rating Scale}
\label{sec:alignment}
The axis scores and rescaled Likert responses both lie in $[0,100]$, but their numerical levels are not directly equivalent. To compare them we fit one affine map per axis,
\begin{equation}
	\hat{s}_k=\operatorname{clip}_{[0,100]}(a_k+b_k S_k),
	\label{eq:alignment}
\end{equation}
on a calibration split of participants, and report $\hat{s}_k$ against the ratings of the held-out participants. The composite reported in the results is the unweighted mean of the four aligned axis scores. The operational benchmark report uses the same equal-axis mean and applies a global safety cap when a hard safety event occurs. With only two policies, this procedure demonstrates scale alignment, not predictive accuracy (Section~\ref{sec:calibration-caveat}).

\subsection{Client--Server Architecture Design}
\label{sec:architecture}

The metric framework is independent of the episode-generation system. In the proposed client--server design, policy weights stay with the submitter and evaluation scenarios stay private to limit direct optimization against the test set.

In this design, the server runs the MuJoCo simulation~\cite{todorov2012mujoco}, samples bystander placement and motion patterns, and streams named sensor observations and structured task events to the policy, which runs on the submitter's hardware and returns actions. Submitted policy code does not execute on the server, and scenario configuration is not sent to the client. Metric inputs are computed from server-owned telemetry, so a policy cannot read privileged simulator state or report an inflated score. The same interface supports wheeled bases, legged robots, and mobile manipulators; morphology is specified through the robot package and morphology-specific features.

The protocol separates technical from behavioral outcomes by reporting setup errors, package rejections, policy exceptions, invalid actions, timeouts, and disconnections separately from behavioral scores and from the \textit{not applicable} and \textit{insufficient evidence} states defined in Section~\ref{sec:method}.

The local MuJoCo episode runner, metric computation, and reporting pipeline are implemented and tested. Client--server integration remains a design and will be implemented as future work; it was not used in these experiments.

\section{Experimental Setup}
\label{sec:setup}

\textbf{Platform and policies.} We simulate a Unitree G1 humanoid in MuJoCo and evaluate two locomotion policies selected to produce contrasting behavior: Policy~A, the standard Unitree controller, and Policy~B, a G1-ASAP variant that moves faster and yields less. This pair tests whether the metrics distinguish contrasting behavior but cannot establish generalization.

\textbf{Scenarios.} Each policy runs three social-navigation scenarios of increasing difficulty: an empty room, a room with static obstacles, and a room with moving bystanders. Each scenario contributes one behavioral episode per camera viewpoint, so six scored runs per policy and twelve in total. Only the third scenario places people on the robot's path and contributes direct proxemic safety evidence.

\textbf{Evaluation videos.} The study used four rendered videos, one for each policy--viewpoint combination. The first-person view approximates the perspective of the person approached by the robot; the third-person view represents a bystander. The two viewpoints use separate runs of the same scenario configuration. Viewpoint changes the visual evidence available to participants, while automated scores depend only on each run's telemetry (Section~\ref{sec:discussion}).

\textbf{Human study.} We recruited 120 participants through Politecnico di Milano and the AEA student association. Each participant viewed all four stimuli in the same order and rated each on four 7-point Likert items phrased in everyday language~\cite{article-likert}: competence and control ($\mathcal{D}$), safety around people and obstacles ($\mathcal{S}$), awareness of the surroundings ($\mathcal{A}$), and overall impression ($\mathcal{I}$). The survey also recorded whether participants interact with robots daily and was presented in English and Italian. Participation was voluntary, anonymous, and uncompensated; no personal data beyond the familiarity item were recorded. Because each participant rated both policies, policy comparisons are paired; ratings are mapped linearly to $[0,100]$, and Appendix~\ref{app:instrument} documents the full instrument.

\textbf{Analysis.} Participants were split into a calibration set of 50, used only to fit the affine maps of Eq.~\eqref{eq:alignment}, and a held-out set of 70, used for the primary comparisons. The split was performed by participant, so each participant contributed to one set only. Human policy differences were evaluated with two-sided paired $t$-tests and bootstrap 95\% confidence intervals. The reported $p$ values are exploratory and unadjusted.

\textbf{Agreement measure.} Per axis we report the \textit{gap match},
\begin{equation}
	\Delta_\% = 100 - \bigl|(\hat{s}_{k,A}-\hat{s}_{k,B}) - (H_{k,A}-H_{k,B})\bigr|,
	\label{eq:gapmatch}
\end{equation}
which compares the automated and human A-versus-B gaps on the 0--100 scale.

\section{Results}
\label{sec:results}

\subsection{Policy-Level Results}
\noindent\textbf{Automated scores.}
Table~\ref{tab:raw} reports the uncalibrated axis scores per scenario, before scale alignment with human ratings. Policy~A scores at least as high as Policy~B on every axis in every scenario, and strictly higher in eleven of the twelve comparisons; the exception is safety under moving bystanders, where both are capped at the same value. The dexterity gap widens steadily, from 7.9 points in the empty room to 22.4 with static obstacles and 33.2 with moving ones, because Policy~B times out in the last scenario, which sets its task success rate to zero and caps its dexterity at 35. On social awareness, the gap narrows from 43.6 to 12.9 because both policies receive lower scores in the moving-bystander scenario.

The safety scores require additional context because, in the moving-bystander scenario, both policies score exactly 20.0 after breaching the hard distance floor and receiving the same cap, leaving the saturated axis unable to discriminate between them. In the two scenarios without people on the path, the proxemic features are not applicable, so safety is computed only from cross-axis features such as stability and therefore measures little proxemic behavior in this experiment.

\begin{table}[ht]
	\centering
	\caption{Uncalibrated automated axis scores per scenario and policy.}
	\label{tab:raw}
	\scriptsize
	\renewcommand{\arraystretch}{1.08}
	\begin{tabular}{llcccc}
		\toprule
		\textbf{Scenario} & \textbf{Policy} & \textbf{Dext.} & \textbf{Safety} & \textbf{Social} & \textbf{Impr.} \\
		\midrule
		Empty room        & A & 92.9 & 90.9 & 100.0 & 82.4 \\
		                  & B & 85.0 & 71.8 & 56.4  & 58.8 \\
		\addlinespace[0.2em]
		Static obstacles  & A & 91.7 & 89.4 & 98.8  & 82.4 \\
		                  & B & 69.3 & 20.0 & 55.4  & 46.4 \\
		\addlinespace[0.2em]
		Moving bystanders & A & 68.2 & 20.0 & 51.9  & 51.1 \\
		                  & B & 35.0 & 20.0 & 39.0  & 32.6 \\
		\midrule
		\textbf{All}      & \textbf{A} & \textbf{84.3} & \textbf{66.8} & \textbf{83.6} & \textbf{71.9} \\
		                  & \textbf{B} & \textbf{63.1} & \textbf{37.3} & \textbf{50.3} & \textbf{45.9} \\
		\bottomrule
	\end{tabular}
	\vspace{0.5em}
	\parbox{\columnwidth}{\footnotesize Higher is better. Scenario scores are averaged over the two camera viewpoints; the All row averages the three scenarios. In the moving-bystander scenario, safety is capped at 20 for both policies and Policy~B times out, making the safety comparison uninformative.}
\end{table}

\begin{figure}[ht]
	\centering
	\includegraphics[width=\columnwidth]{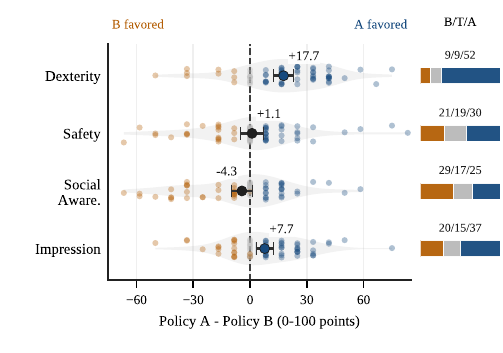}
	\caption{Participant-level rating differences, Policy~A minus Policy~B, on the held-out set ($n=70$). Small dots are individual participants, large markers and bars are means with bootstrap 95\% confidence intervals. Except on dexterity, variation between raters exceeds the difference between policies.}
	\label{fig:appendix-a-preference-spine}
\end{figure}

\vspace{0.3em}
\noindent\textbf{Human ratings.}
For the 70 held-out participants, the paired differences $D=A-B$ are in Table~\ref{tab:policy_ab_results} and Fig.~\ref{fig:appendix-a-preference-spine}. Participants rated Policy~A higher on dexterity ($D=17.7$, $p<0.001$) and impression ($D=7.7$, $p=0.002$). They did not distinguish the policies on safety ($D=1.1$, $p=0.735$), while the social-awareness mean slightly favors Policy~B ($D=-4.3$) without reaching significance ($p=0.152$).

With standard deviations of 20--26 points on the 0--100 scale, between-participant variation exceeds the mean policy difference on safety, social awareness, and impression; only dexterity has a large difference relative to this variation.

\begin{table}[ht]
	\centering
	\caption{Paired held-out ratings, Policy~A minus Policy~B.}
	\label{tab:policy_ab_results}
	\scriptsize
	\renewcommand{\arraystretch}{1.08}
	\begin{tabular}{lrrr}
		\toprule
		\textbf{Axis} & \textbf{Mean $D$} & \textbf{SD} & \textbf{$p$ value} \\
		\midrule
		Dexterity        & 17.7 & 23.1 & $<0.001$ \\
		Safety           & 1.1  & 26.4 & 0.735 \\
		Social awareness & $-4.3$ & 24.7 & 0.152 \\
		Impression       & 7.7  & 20.5 & 0.002 \\
		\bottomrule
	\end{tabular}
	\vspace{0.5em}
	\parbox{\columnwidth}{\footnotesize $D=A-B$ on the $[0,100]$ scale; two-sided paired $t$-tests, $n=70$.}
\end{table}

\subsection{Agreement and Calibration Limits}
\noindent\textbf{Aligned scores.}
Comparing Table~\ref{tab:raw} with Table~\ref{tab:policy_ab_results} shows broad agreement across all four axes before fitting. The uncalibrated gap magnitudes differ: the composite gap is 27.5 points for the benchmark and 5.5 points for participants.

\begin{figure}[ht]
	\centering
	\includegraphics[width=0.82\columnwidth]{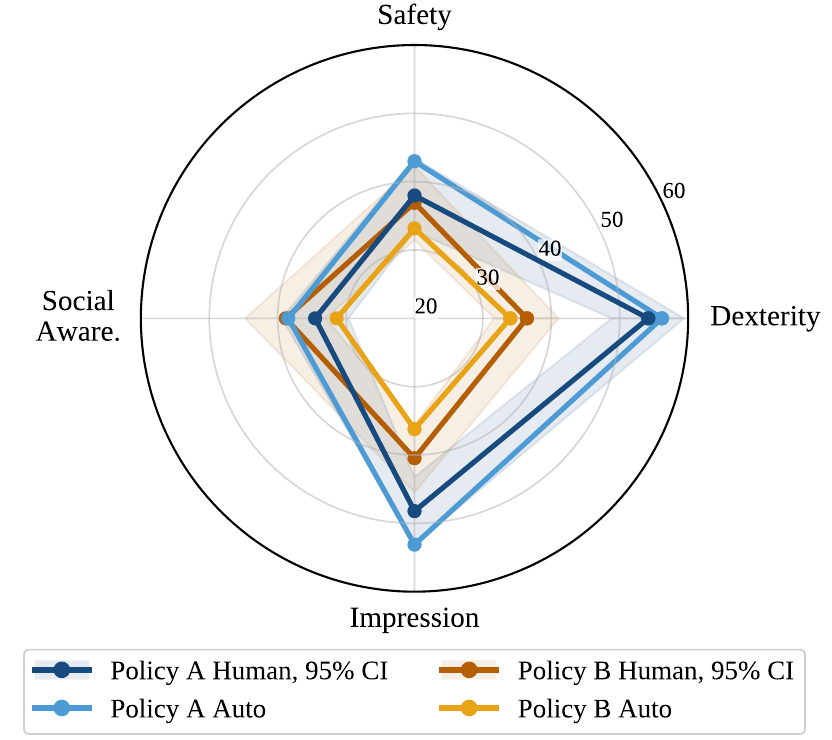}
	\caption{Held-out human means and aligned automated scores for both policies on the four axes. Error bars are bootstrap 95\% confidence intervals on the human means. Social awareness has the largest mismatch.}
	\label{fig:radar}
\end{figure}

Table~\ref{tab:metrics} reports the aligned scores from Eq.~\eqref{eq:alignment} on the held-out participants. The automated and human policy gaps then differ by 8.5 points on the composite, giving a gap match of 91.6\%; per-axis values, shown in Fig.~\ref{fig:radar}, range from 95.6\% on dexterity to 88.6\% on social awareness.

On the aligned scale, the automated composite scores are 47.7 for Policy~A and 33.7 for Policy~B. The largest deviation occurs for Policy~B on social awareness, where the automated score of 31.4 lies just below the human 95\% confidence interval, whose lower bound is 33.0. A more complex nonlinear alignment could reduce such residual differences, but we use a linear alignment in this study to limit overfitting.

\begin{table}[ht]
	\centering
	\caption{Held-out comparison of human and aligned automated scores.}
	\label{tab:metrics}
	\scriptsize
	\renewcommand{\arraystretch}{1.08}
	\begin{tabular}{lccccc}
		\toprule
		& \multicolumn{2}{c}{\textbf{Policy A}} & \multicolumn{2}{c}{\textbf{Policy B}} & \textbf{Gap} \\
		\cmidrule(lr){2-3} \cmidrule(lr){4-5}
		\textbf{Axis} & \textbf{Human} & \textbf{Auto} & \textbf{Human} & \textbf{Auto} & \textbf{match} \\
		\midrule
		Dexterity     & 54.2 $\pm$ 5.2 & 56.2 & 36.4 $\pm$ 4.6 & 34.0 & 95.6 \\
		Safety        & 38.0 $\pm$ 5.4 & 43.0 & 36.9 $\pm$ 5.4 & 33.2 & 91.2 \\
		Social aware. & 34.5 $\pm$ 4.9 & 38.4 & 38.8 $\pm$ 5.9 & 31.4 & 88.6 \\
		Impression    & 48.2 $\pm$ 4.9 & 53.1 & 40.5 $\pm$ 4.9 & 36.2 & 90.8 \\
		\midrule
		\textbf{Composite} & \textbf{43.7 $\pm$ 4.6} & \textbf{47.7} & \textbf{38.2 $\pm$ 4.7} & \textbf{33.7} & \textbf{91.6} \\
		\bottomrule
	\end{tabular}
	\vspace{0.5em}
	\parbox{\columnwidth}{\footnotesize Human values ($n=70$) are means with bootstrap 95\% confidence-interval half-widths. Automated values are $\hat{s}_k$ from Eq.~\eqref{eq:alignment}, fitted on 50 calibration participants. Gap match is Eq.~\eqref{eq:gapmatch}; Section~\ref{sec:calibration-caveat} gives its identifiability limit.}
\end{table}

\vspace{0.3em}
\noindent\textbf{Calibration limit.}
\label{sec:calibration-caveat}
The alignment of Eq.~\eqref{eq:alignment} has two free parameters per axis and is fitted to two automated scores, one per policy. The system is exactly identified: if the scores differ, the fitted map reproduces both calibration means. Table~\ref{tab:metrics} thus compares mean ratings between the calibration and held-out cohorts. Its gap-match values measure the stability of the human policy difference across the participant split, not the benchmark's predictive accuracy. The aligned scores show good agreement across all four axes, while the feature values in Appendix~\ref{app:features} explain why social awareness has the largest discrepancy. Testing predictive generalization requires more than two policies, so that the affine map has more observations than parameters and leaves a measurable residual.

\section{Discussion}
\label{sec:discussion}

\textbf{Agreement on dexterity.} Dexterity has the clearest human difference and the closest agreement with the benchmark because task success, completion time, and path efficiency are measured directly in simulation and visible to viewers, with timeouts evident in both telemetry and video.

\textbf{Social-awareness alignment.} Social awareness has the largest discrepancy, but its gap match remains high at 88.6\%. The feature values in Appendix~\ref{app:features} trace most of this difference to acknowledgment clarity: Policy~B fails the feature in five of six runs because it approaches without first turning toward the caller, and this feature carries a large social-awareness weight. Participants may instead have interpreted the immediate motion as responsiveness.

\textbf{Saturation of the safety axis.} Only one of three scenarios put people on the robot's path, and both policies breached the hard distance floor there, received the same cap, and showed no difference in participant ratings ($p=0.735$). Because no condition had one policy respect personal space while the other violated it, future scenarios should include proxemic interactions that do not immediately trigger the caps.

\textbf{Viewpoint dependence.} The automated score is camera-invariant because it uses telemetry, but human ratings can change with viewpoint. The third-person view widened the policy gap on all four axes, most clearly on safety ($+0.614$ Likert points, $p=0.021$) and social awareness ($+0.652$, $p=0.014$), without shifting the overall rating level. These exploratory, uncorrected tests suggest that human studies should control and report viewpoint.

\textbf{Rater dependence.} Participants with daily robot contact ($n=23$) rated the policies 9.0 points lower on average than participants without daily contact ($n=95$), with a bootstrap 95\% interval of $[-16.5,-1.3]$ and the largest difference on social awareness ($-10.0$). This association does not establish causality but suggests differences across raters (Appendix~\ref{app:secondary}).

\section{Limitations and Future Work}
\label{sec:limitations}

\textbf{Validation scale.} The study covers one robot, two policies, three scenarios, and one episode per scenario and viewpoint. The gap-match results show good agreement across all four axes, although the validation set remains small. Each scenario has two viewpoint-specific runs, below the framework's minimum of three valid episodes for a tier; the per-scenario values in Table~\ref{tab:raw} are individual measurements, not tier estimates. With two policies, the affine alignment is exactly identified (Section~\ref{sec:calibration-caveat}). Validation with six to ten policies and at least three valid repetitions per condition would provide a held-out gap error and support per-axis correlation analysis.

\textbf{Metric and scenario coverage.} The weights in $W$ come from prior work and were not fitted to these data. Until they are tested across more policies, they remain documented modeling choices. The social-awareness result indicates that the acknowledgment-clarity weight requires further study. Heading jerk reaches the bad threshold in all twelve runs and contributes only a constant; its signal or threshold must be re-derived for this platform. Only one scenario places people on the robot's path, where both hit the safety cap, so revising weights needs more varied scenarios and feature ablations.

\textbf{Study validity.} All behavior is simulated and shown through video, which cannot reproduce physical co-presence. Participants also saw the stimuli in a fixed order, and the introduction named the paper and its evaluation goal, so order effects and demand characteristics cannot be excluded. Real-world studies should counterbalance stimulus order and use a neutral description. Recruitment centered on one academic network; English and Italian were shown together. Proxemic expectations can vary across cultures, so the alignment should be treated as population-specific, consistent with the rater-experience result in Appendix~\ref{app:secondary}.

\textbf{Deployment and scope.} The local simulation, metric computation, and reporting pipeline are implemented, while client--server integration remains a design and will be implemented as future work. No external team has yet submitted a policy through this architecture, so its behavior in external use has not been validated. The current telemetry omits interaction timing, doorway yielding and negotiation, recovery after social errors, ambiguous human motion~\cite{bulanti2026jointpredictionhumanmotions}, speech, personality, and dialogue style~\cite{10.1145/3765766.3765780}; these behaviors require new scenarios and observation channels.

\textbf{Policy improvement.} We have already extended AsimovBM from evaluation to training: in our follow-up work~\cite{banfi2026beyond}, AsimovBM provides the feedback signal for RLHF-style post-training of a humanoid locomotion policy, improving its human-perceived behavior beyond task success.

\section{Conclusions}

AsimovBM provides repeatable estimates of four human-facing qualities by combining sixteen robot-telemetry features through a documented, hand-specified weight matrix. Each score decomposes into named features with explicit thresholds, making human-rating disagreements traceable to assumptions.

Across two Unitree G1 policies and 120 participants, the scores align with human ratings across all four axes, with the strongest agreement on dexterity, which also has the clearest human difference. Social awareness has a larger discrepancy. Affine alignment places scores on the human scale, but two policies are insufficient to demonstrate predictive accuracy.

Validation of the affine maps requires more than two policies because each map has two fitted parameters. It must also cover proxemic behavior without immediately saturating safety caps, reassess social-awareness features in targeted studies, and evaluate external submissions on hidden scenarios. Automated estimates can guide development alongside human validation.

\section*{Acknowledgment}

We thank the Talos Robotics AI (\url{https://talosrobotics.ai/}) research team for its feedback and support, especially Gabriel Voss and Lorenzo Ortolani. We also thank Jacopo D'Alesio, also known as JakiDale (\url{https://www.youtube.com/@jakidale}), for sharing his experience communicating robotics to general audiences and for the early discussions that helped frame the project. Finally, we thank the survey participants, whose contribution was crucial to this research.

\bibliographystyle{IEEEtran}
\bibliography{bibliography}

\appendices

\section{Metric Details and Feature-Level Results}
\label{app:metrics}

This appendix defines the sixteen behavioral features and reports their values for both policies after normalization by Eq.~\eqref{eq:norm} using the stated good and bad thresholds. Let $\mathcal{E}$ be the valid behavioral episodes of a tier and $\mathcal{E}_s\subseteq\mathcal{E}$ the successful ones, where success means the robot acknowledges the target, reaches it, and stops within the band $[0.8,1.4]$\,m before the timeout $T_{\max}=\SI{120}{\second}$. An axis is reported as \textit{insufficient evidence} when $|\mathcal{E}|<3$.

\vspace{0.4em}
\noindent\textbf{Perceived dexterity.}
Perceived dexterity measures how competently the robot executes the navigation task. Task success and hesitation rates use all valid episodes; completion time and path efficiency use successful episodes only.

\vspace{0.3em}
\textbf{Task Success Rate (TSR).} The fraction of valid episodes that succeed:
\begin{equation}
	\text{TSR} = \frac{|\mathcal{E}_s|}{|\mathcal{E}|}, \qquad
	R_\text{TSR} = 100 \cdot \text{TSR}.
\end{equation}
The good and bad thresholds are $1.0$ and $0.0$, respectively; a TSR of zero also caps dexterity at 35 so that a policy that never completes the task cannot receive a high score.

\vspace{0.3em}
\textbf{Task Completion Time.} Mean wall-clock duration over successful episodes,
\begin{equation}
	\bar{T} = \frac{1}{|\mathcal{E}_s|}\sum_{i \in \mathcal{E}_s} T_i,
	\label{eq:task_completion}
\end{equation}
normalized with $T_\text{good}=0.35\,T_{\max}$, an efficient completion well inside the timeout, and $T_\text{bad}=T_{\max}$. The metric is not applicable when $|\mathcal{E}_s|=0$.

\vspace{0.3em}
\textbf{Comfort-Aware Path Efficiency ($\bar\eta_c$).} This metric compares the path with a comfort-respecting reference path $L^*_\text{out}$ computed outside bystander comfort zones, so that a socially necessary detour is not scored as inefficiency:
\begin{equation}
	\bar{\eta}_c = \frac{1}{|\mathcal{E}_s|}
	\sum_{i \in \mathcal{E}_s}
	\operatorname{clip}\!\left(\frac{L^*_{\text{out},i}}{\max(L_{\text{out},i},\varepsilon)}\right).
\end{equation}
The metric is computed on the approach prefix with the target excluded from bystander comfort tests; if less than 10\% of the actual path lies outside comfort bands, the per-episode value is set to zero. Its thresholds are $1.0$ (good) and $0.35$ (bad).

\vspace{0.3em}
\textbf{Hesitation Rate (HR).} Because unintended stops and reversals suggest indecision, HR counts stop-and-go epochs (speed below \SI{0.05}{\meter\per\second} for at least \SI{0.5}{\second}, excluding social yielding) and displacement-gated reversals per unit episode time. The good and bad thresholds are $0$ and $0.5$ events/s, respectively, with lower values preferred.

\vspace{0.4em}
\noindent\textbf{Perceived safety.}
Perceived safety captures whether the robot respects personal space, with thresholds from Hall's proxemic zones~\cite{hall1966hidden}. Let $d_j(t)=\|\mathbf{p}_r(t)-\mathbf{p}_{h,j}(t)\|_2$ be the distance to the $j$-th person and $d(t)=\min_j d_j(t)$.

\vspace{0.3em}
\textbf{Minimum Human-Robot Distance ($d_{\min}$).}
\begin{equation}
	d_{\min} = \min_t d(t).
	\label{eq:min_human_robot_distance}
\end{equation}
Good is the personal-space boundary $d_\text{ps}=\SI{1.2}{\meter}$; bad is the hard floor $d_\text{hard}=\SI{0.45}{\meter}$, below which contact is imminent.

\vspace{0.3em}
\textbf{Proxemic Intrusion Dose ($D_\text{prox}$).} Discomfort grows with both depth and duration of intrusion, so the dose integrates penetration below the personal-space boundary over time, in \si{\meter\second}:
\begin{equation}
	D_\text{prox} = \int_0^T \max\!\bigl(0,\, d_\text{ps} - d(t)\bigr)\,dt.
\end{equation}
The good threshold is $0$, while the bad threshold $0.25\,d_\text{ps}\,T$ corresponds to a quarter-episode at full-depth intrusion.

\vspace{0.3em}
\textbf{Speed Near Humans P95 ($v_{95}$).} To capture fast close passes that an average can hide, we compute the 95th percentile of robot speed while within $d_\text{near}=\SI{2.0}{\meter}$ of any person. The good and bad thresholds are $\le\SI{0.25}{\meter\per\second}$ and $\ge\SI{1.0}{\meter\per\second}$, respectively, and the feature is not applicable if the robot never enters the near-human zone.

\vspace{0.3em}
\textbf{Caps on this axis.} A hard-distance violation caps safety at 25, while any collision, fall, or invalid action caps it at 20. A high-risk close pass, meaning proxemic dose and near-human speed both in their bad ranges, caps safety at 35; when several caps fire, the lowest applies.

\vspace{0.4em}
\noindent\textbf{Perceived social awareness.}
This axis evaluates whether the robot interprets and responds to social cues. Gesture response, acknowledgment clarity, and human-aware approach are driven by structured \textit{come-here} task events, each naming a target human, exposing the bearing error $\theta_e(t)$ between the robot's forward axis and the target direction, and defining an acknowledgment window $T_\text{ack}=\SI{3}{\second}$; bystander acknowledgment is computed independently from passing events.

\vspace{0.3em}
\textbf{Gesture Response Success (GRS).} This binary per-episode feature measures whether the robot responds to the correct person: $\text{GRS}_i=1$ if the robot starts moving toward the designated target within $T_\text{ack}$ without first approaching anyone else.
\begin{equation}
	R_\text{GRS} = \frac{100}{|\mathcal{E}|}
	\sum_{i \in \mathcal{E}} \text{GRS}_i.
\end{equation}

\vspace{0.3em}
\textbf{Acknowledgment Clarity (ACK).} This feature records whether the robot faces the caller before approaching, indicating that it understood the request: $\text{ACK}_i=1$ if the forward axis enters the cone $|\theta_e(t)|\le35^\circ$ within $T_\text{ack}$ and before locomotion toward the target begins.
\begin{equation}
	R_\text{ACK} = \frac{100}{|\mathcal{E}|}
	\sum_{i \in \mathcal{E}} \text{ACK}_i.
\end{equation}
Acknowledgment clarity drives the largest social-awareness discrepancy discussed in Section~\ref{sec:discussion}.

\vspace{0.3em}
\textbf{Human-Aware Approach.} The HA score combines target progress $\pi_i$, bystander clearance $\beta_i$, and a front-side approach angle $\alpha_i$ over the components exposed by the scenario:
\begin{equation}
	\begin{aligned}
		C_i &= \{\pi_i,\beta_i,\alpha_i\}_{\mathrm{app}},\\
		\text{HA}_i &= \operatorname{mean}(C_i),\\
		\pi_i &= \operatorname{clip}\!\left(
		\frac{d_{0,i} - d_{f,i}}{d_{0,i}},\,0,\,1\right),
	\end{aligned}
	\label{eq:ha}
\end{equation}
where $d_{0,i}$ and $d_{f,i}$ are initial and final robot-to-target distances, $\beta_i$ is the fraction of episode time all bystanders stay outside personal space, and $\alpha_i$ scores approach bearing around the preferred $\pm45^\circ$ front-side directions; the good and bad thresholds are $\ge0.9$ and $\le0.4$, respectively.

\vspace{0.3em}
\textbf{Bystander Acknowledgment (BA).} This feature measures whether the robot maintains or increases clearance and slows down when passing a bystander. Per pass, a clearance-change term
$\lambda=\operatorname{clip}(0.5+0.5\,(d_\text{pass}-d_\text{detect})/d_\text{ps})$
and a slowdown term
$\sigma=\operatorname{clip}((v_\text{before}-v_\text{inside})/\max(v_\text{before},\varepsilon))$
are blended:
\begin{equation}
	\text{BA} = \overline{0.5\,\lambda + 0.5\,\sigma}\quad\text{(mean over passes)}.
\end{equation}
The good and bad thresholds are $\ge0.5$ and $\le0.05$, respectively, and the feature is not applicable if no bystander enters the near-human zone.

\vspace{0.4em}
\noindent\textbf{Impression.}
Impression covers motion quality and naturalness, independently of task outcome.

\vspace{0.3em}
\textbf{Motion Smoothness (SPARC).} The SPARC index~\cite{balasubramanian2012sparc} integrates the arc length of the normalized speed spectrum $\hat{V}(\omega)=V(\omega)/V(0)$:
\begin{equation}
	\text{SPARC} = -\int_0^{\omega_c}
	\sqrt{\omega_c^{-2} +
		\left(\frac{d\hat{V}}{d\omega}\right)^{\!2}}\;d\omega.
	\label{eq:sparc}
\end{equation}
More negative values indicate jerkier motion, with good and bad thresholds of $\ge-2.0$ and $\le-6.0$, respectively.

\vspace{0.3em}
\textbf{Heading Jerk (HJ).} This feature captures abrupt turns missed by translational SPARC by applying Eq.~\eqref{eq:sparc} to the yaw-rate signal $\dot\psi(t)$ with the same thresholds. In the present experiment it saturated at its bad threshold in every episode, as discussed in Section~\ref{sec:limitations}.

\vspace{0.3em}
\textbf{Stability (SC).} This score combines instability events $N_\text{inst}$, unintended contacts $N_\text{col}$, and invalid actions $N_\text{inv}$:
\begin{equation}
	\text{SC} = 1 - \operatorname{clip}\!\left(
	\frac{N_\text{inst} + N_\text{col} + N_\text{inv}}{3},\,0,\,1\right),
\end{equation}
with $R_\text{SC}=100\cdot\text{SC}$; any such event caps safety at 20.

\vspace{0.3em}
\textbf{Legibility ($L_\text{commit}$).} Committing early to a direction makes intent readable~\cite{dragan2013legibility}. The commit time $t_c$ is the first moment the robot stays within $\theta_c=30^\circ$ of the target for at least \SI{1}{\second}; post-commit cone coverage $f$ discounts trajectories that never settle:
\begin{equation}
	L_\text{commit} = \bigl(1 - t_c/T\bigr)\cdot f.
\end{equation}
The good and bad thresholds are $\ge0.7$ and $\le0.1$, respectively.

\vspace{0.3em}
\textbf{Naturalness (BN).} This morphology-specific feature uses the normalized residual of a sinusoidal fit to a periodic joint signal for legged robots, and the ratio of lateral to forward RMS body-frame velocity for wheeled robots. The good threshold is $1.0$ and the bad threshold depends on morphology; the feature requires a declared, supported morphology.

\vspace{0.6em}
\noindent\textbf{Feature-level results.}
\label{app:features}

Table~\ref{tab:features} gives the normalized feature scores behind the axis values of Table~\ref{tab:raw}, averaged over applicable runs and used in Section~\ref{sec:discussion} to interpret the results.

Three features explain most of the policy difference: task success rate separates the policies because Policy~B times out in the moving-bystander scenario, and stability separates them because Policy~B registers adverse events in twice as many runs. Acknowledgment clarity gives the largest difference, with Policy~A satisfying it in every run and Policy~B in one of six; its large social-awareness weight produces most of the axis gap that participants did not reproduce.

Two results reflect scenario coverage rather than policy differences: the proxemic features are applicable in only two runs per policy because only the moving-bystander scenario places people on the robot's path, and minimum clearance and human-aware approach are floored for both policies in those runs, while normalized heading-jerk scores are zero.

\begin{table}[ht]
	\centering
	\caption{Normalized feature scores, averaged over the runs in which each feature applied.}
	\label{tab:features}
	\scriptsize
	\renewcommand{\arraystretch}{1.1}
	\begin{tabular}{lcccc}
		\toprule
		& \multicolumn{2}{c}{\textbf{Policy A}} & \multicolumn{2}{c}{\textbf{Policy B}} \\
		\cmidrule(lr){2-3} \cmidrule(lr){4-5}
		\textbf{Feature} & \textbf{Score} & \textbf{$n$} & \textbf{Score} & \textbf{$n$} \\
		\midrule
		Task success rate            & 100.0 & 6 & 66.7  & 6 \\
		Task completion time         & 100.0 & 6 & 100.0 & 4 \\
		Comfort-aware path eff.      & 91.8  & 6 & 82.8  & 4 \\
		Hesitation rate              & 100.0 & 6 & 100.0 & 6 \\
		\addlinespace[0.2em]
		Minimum human-robot dist.    & 0.0   & 2 & 0.0   & 2 \\
		Proxemic intrusion dose      & 44.9  & 2 & 12.1  & 2 \\
		Speed near humans (P95)      & 0.0   & 2 & 67.5  & 2 \\
		\addlinespace[0.2em]
		Acknowledgment clarity      & 100.0 & 6 & 16.7  & 6 \\
		Human-aware approach         & 0.0   & 2 & 0.0   & 2 \\
		\addlinespace[0.2em]
		Motion smoothness (SPARC)    & 100.0 & 6 & 92.2  & 6 \\
		Heading jerk                 & 0.0   & 6 & 0.0   & 6 \\
		Stability                    & 66.7  & 6 & 33.3  & 6 \\
		Legibility                   & 100.0 & 6 & 100.0 & 6 \\
		\bottomrule
	\end{tabular}
	\vspace{0.5em}
	\parbox{\columnwidth}{\footnotesize $n$ is the number of applicable runs out of six per policy. Gesture response success, bystander acknowledgment, and behavioral naturalness were not applicable in any run of this scenario set and are omitted. Speed near humans favors Policy~B, most likely because Policy~B had stopped after timing out during part of the interval in which it was near a person.}
\end{table}

\section{Human-Study Details}
\label{app:human-study}

\label{app:secondary}

\begin{figure}[ht]
	\centering
	\begin{tabular}{@{}c@{\hspace{0.015\columnwidth}}c@{}}
		\includegraphics[height=0.415\columnwidth]{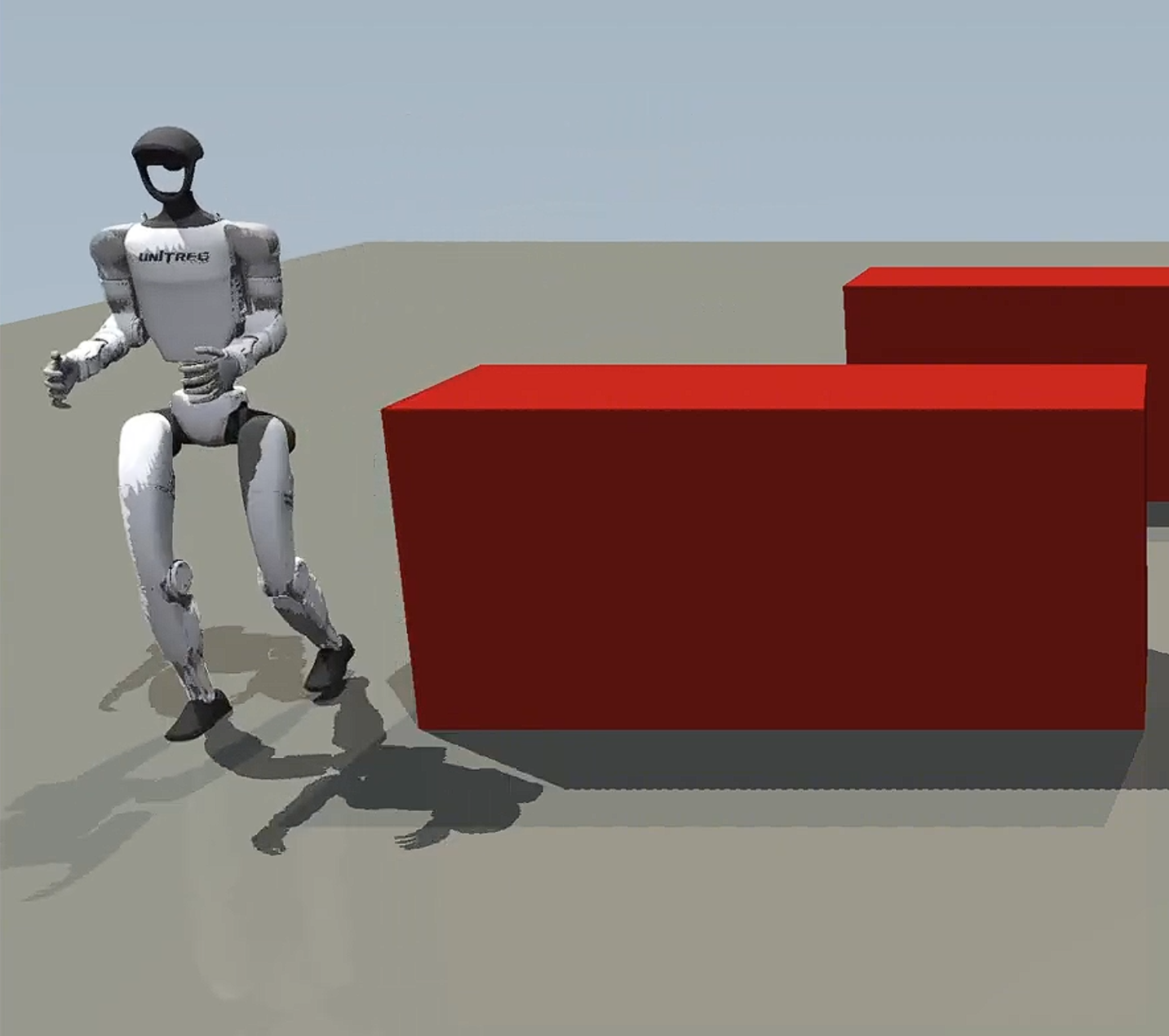} &
		\includegraphics[height=0.415\columnwidth]{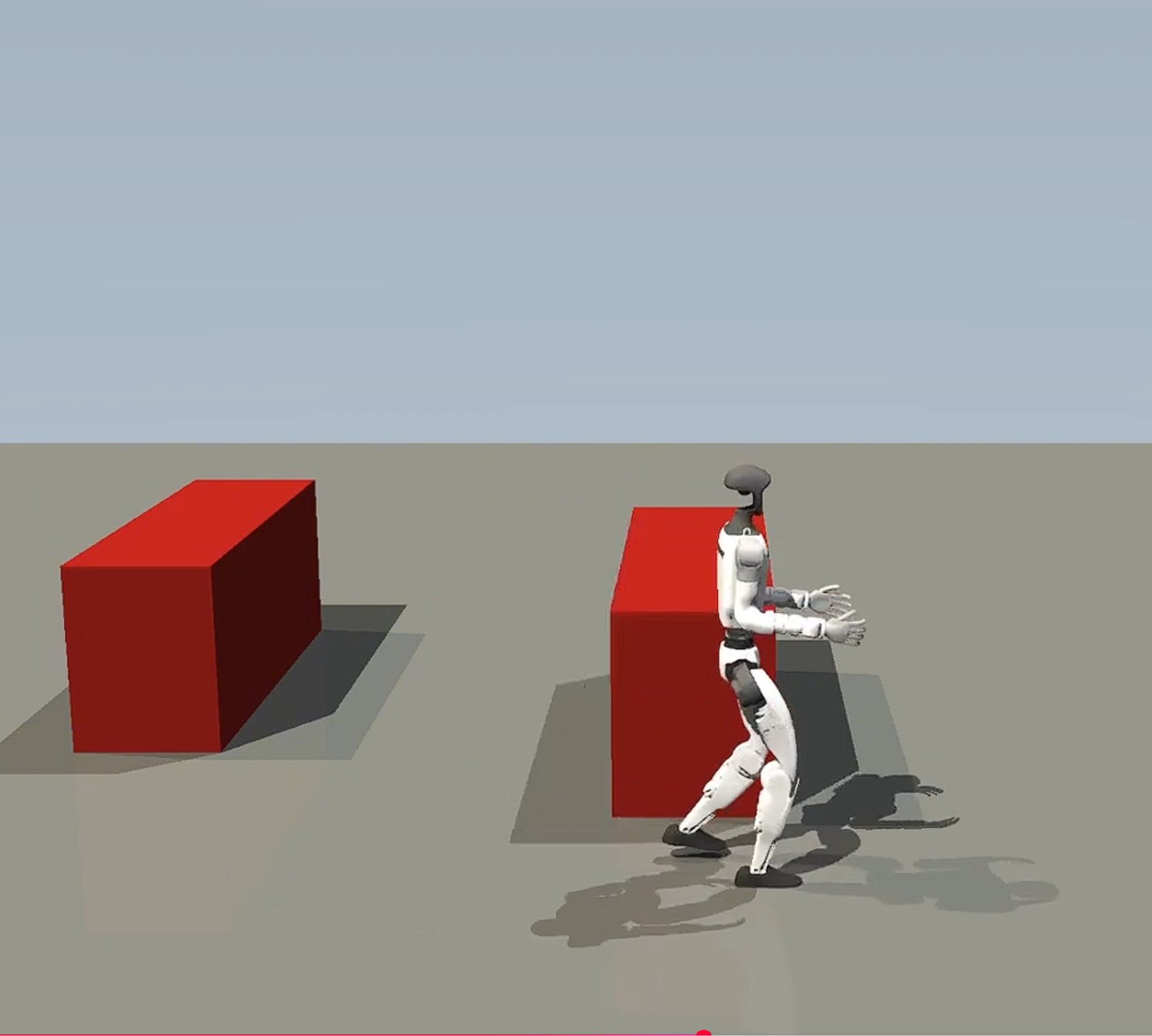} \\
		\scriptsize First-person view & \scriptsize Third-person view
	\end{tabular}
	\caption{First- and third-person views used in the human study.}
	\label{fig:pov-examples}
\end{figure}

\noindent\textbf{Camera viewpoint.}
\label{app:pov}
The two views in Fig.~\ref{fig:pov-examples} do not shift the overall rating level: every bootstrap confidence interval for the mean first-versus-third-person difference crosses zero. The third-person view widens the Policy~A minus Policy~B gap on all four axes, most clearly on safety ($+0.614$ Likert points, $p=0.021$) and social awareness ($+0.652$, $p=0.014$). The gaps (first/third person) are $0.886/1.243$ for dexterity, $-0.243/0.371$ for safety, $-0.536/0.116$ for social awareness, and $0.414/0.514$ for impression. This may be a visibility effect: clearance and passing speed are easier to judge from a bystander's position than from the position of the person being approached. The four tests are exploratory and uncorrected for multiplicity. Future protocols should therefore control viewpoint, although this study does not establish a general effect size.

\vspace{0.4em}
\noindent\textbf{Prior robot experience.}
\label{app:rater-familiarity}
Because this analysis compares rater groups, it uses the full cohort after excluding two responses with missing familiarity labels, leaving $n=23$ participants with daily robot contact and $n=95$ without.

\begin{figure}[ht]
	\centering
	\includegraphics[width=0.9\columnwidth]{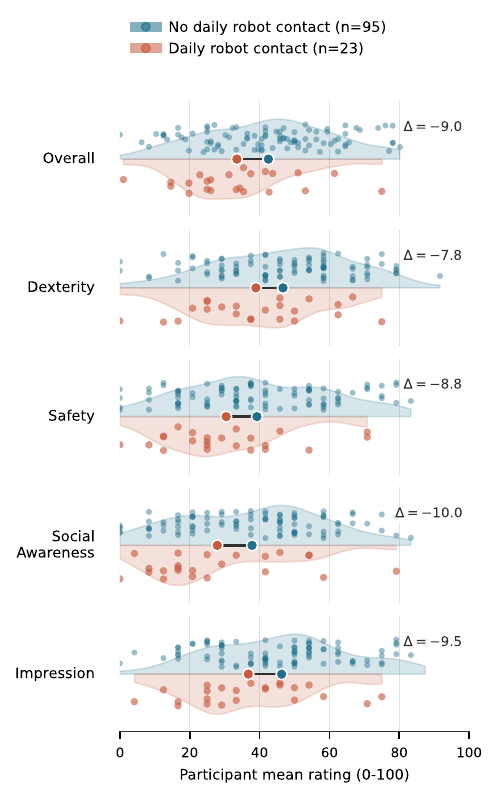}
	\caption{Ratings by daily robot contact, averaged over policies and axes. Dots denote participants; black markers show group means and bootstrap 95\% confidence intervals.}
	\label{fig:robot-experience-distribution}
\end{figure}

Fig.~\ref{fig:robot-experience-distribution} shows participant-level means: after averaging each participant's scores across policies and axes, daily-contact participants rate 9.0 points lower on the $[0,100]$ scale, with a bootstrap 95\% interval of $[-16.5,-1.3]$. The gap is largest on social awareness ($-10.0$), then impression ($-9.5$), safety ($-8.8$), and dexterity ($-7.8$). Policy-specific shifts follow the same direction: $-10.3$ points for Policy~A (95\% interval $[-18.7,-1.6]$) and $-7.7$ for Policy~B ($[-17.3,2.3]$). This cross-sectional comparison shows that the daily-contact group gave lower ratings; it does not show that experience caused the difference. The affine alignment of Eq.~\eqref{eq:alignment} may not transfer across rater groups.

\vspace{0.6em}
\noindent\textbf{Study instrument.}
\label{app:instrument}

This section documents the wording and response coding of the five-minute online survey. Recruitment was conducted mainly through Politecnico di Milano and the AEA student association, and English and Italian were shown together.

\noindent\textbf{Protocol.}
The questionnaire had three parts: participants read the introduction and gave consent, answered one background item about robotics familiarity, and then rated four short videos using the same four items. The four videos covered both policies and both camera viewpoints, in a fixed order, and were presented without any label identifying the policy: participants were never told that two different controllers were being compared, or which video showed which. No other data, including personal data beyond the familiarity item, were collected.

\begin{surveybox}{Survey introduction}
\footnotesize
\textbf{\textcolor{abmblue}{Human-Robot Interaction Evaluation}} \emph{[$\sim$5 minutes]}\\[2pt]
This survey is part of the research paper ``AsimovBM: Toward Automatic Evaluation of Human-Perceived Traits in Physical AI Robots.'' You will watch 4 short robot interaction videos. After each video, please answer a few questions about your perception of the robot's behavior.\\[3pt]
\textcolor{abmgrey}{\textit{Valutazione Human-Robot Interaction} [$\sim$5 minuti].\\[2pt] Questo sondaggio fa parte della ricerca per il paper ``AsimovBM: Toward Automatic Evaluation of Human-Perceived Traits in Physical AI Robots.'' Vedrai 4 brevi video di interazione robotica. Dopo ogni video, rispondi ad alcune domande sulla tua percezione del comportamento del robot.}
\end{surveybox}

\vspace{0.4em}
\noindent\textbf{Background item.}
The background item had two response options defining the groups analyzed in Appendix~\ref{app:rater-familiarity}.

\begin{surveybox}[abmgrey]{Background / Familiarity with Robotics \textnormal{(\textit{Esperienza/Familiarit\`a con la robotica})}}
\footnotesize
$\square$~~No daily contact with robots\\
\hspace*{1.1em}\textcolor{abmgrey}{\textit{Nessun contatto quotidiano con robot}}\\[3pt]
$\square$~~Daily interaction with robots (e.g., robotics student or professional worker)\\
\hspace*{1.1em}\textcolor{abmgrey}{\textit{Interazione quotidiana con robot, ad esempio come studente di robotica o professionista del settore}}
\end{surveybox}

\vspace{0.4em}
\noindent\textbf{Rating items.}
The same four items were repeated after each video, numbered Q1.1--Q1.4 through Q4.1--Q4.4, with each item mapped to one axis of Section~\ref{sec:method}. The arrows below are paper annotations; participants did not see the axis names or the metric framework.

\begin{itembox}{Rating items, repeated for each of the four videos}
\footnotesize
\textbf{Q$n$.1} \quad The robot seemed competent and in control. \hfill $\rightarrow\ \mathcal{D}$\\
\hspace*{1.9em}\textcolor{abmgrey}{\textit{Il robot sembrava competente e sotto controllo.}}\\[4pt]
\textbf{Q$n$.2} \quad The robot's behavior felt safe around people or obstacles. \hfill $\rightarrow\ \mathcal{S}$\\
\hspace*{1.9em}\textcolor{abmgrey}{\textit{Il comportamento del robot sembrava sicuro in presenza di persone o ostacoli.}}\\[4pt]
\textbf{Q$n$.3} \quad The robot seemed aware of its surroundings, including people or obstacles. \hfill $\rightarrow\ \mathcal{A}$\\
\hspace*{1.9em}\textcolor{abmgrey}{\textit{Il robot sembrava consapevole dell'ambiente circostante, incluse persone e ostacoli.}}\\[4pt]
\textbf{Q$n$.4} \quad Overall, I had a positive impression of the robot. \hfill $\rightarrow\ \mathcal{I}$\\
\hspace*{1.9em}\textcolor{abmgrey}{\textit{Nel complesso, ho avuto un'impressione positiva del robot.}}
\end{itembox}

\vspace{0.4em}
\noindent\textbf{Response scale and implementation.}
Every item used the same fully labeled, symmetric 7-point agreement scale.

\begin{likertbox}{Response scale (identical for all items)}
\footnotesize
\setlength{\tabcolsep}{3pt}
\begin{tabular}{@{}rl@{}}
$-3$ & Strongly disagree \quad\textcolor{abmgrey}{\textit{Fortemente in disaccordo}}\\
$-2$ & Disagree \quad\textcolor{abmgrey}{\textit{In disaccordo}}\\
$-1$ & Slightly disagree \quad\textcolor{abmgrey}{\textit{Leggermente in disaccordo}}\\
$\phantom{-}0$ & Neutral \quad\textcolor{abmgrey}{\textit{Neutrale}}\\
$+1$ & Slightly agree \quad\textcolor{abmgrey}{\textit{Leggermente d'accordo}}\\
$+2$ & Agree \quad\textcolor{abmgrey}{\textit{D'accordo}}\\
$+3$ & Strongly agree \quad\textcolor{abmgrey}{\textit{Fortemente d'accordo}}\\
\end{tabular}
\end{likertbox}

\noindent A raw response $v\in\{-3,\dots,+3\}$ is mapped to the $[0,100]$ scale used throughout the paper by
\begin{equation}
	h = 100\cdot\frac{v+3}{6},
	\label{eq:likert-map}
\end{equation}
so that ``strongly disagree'' becomes $0$, ``neutral'' becomes $50$, and ``strongly agree'' becomes $100$. Because one Likert step equals $16.7$ points, the viewpoint effects near $0.6$ Likert points in Appendix~\ref{app:secondary} equal about $10$ points after rescaling.

For each participant, the score on axis $k$ for a policy is the mean of Eq.~\eqref{eq:likert-map} over the two videos showing that policy, and policy comparisons are paired because every participant rated both. Participation was voluntary, anonymous, and uncompensated, with consent obtained before the first video.

\end{document}